\documentclass[11pt]{article}
\usepackage[margin=1in]{geometry}
\usepackage[T1]{fontenc}
\usepackage{lmodern}
\usepackage{microtype}
\usepackage{booktabs}
\usepackage{amsmath}
\usepackage{graphicx}
\usepackage{xcolor}
\usepackage[hidelinks]{hyperref}
\usepackage[numbers,sort&compress]{natbib}

\newcommand{\pg}{\textsc{ProvGauge}}

\title{Auditing RAG and Agent-Memory Evaluations\\with Measured Error Rates}
\author{Jason McInerney\\ProvSight LLC\\\texttt{jason@provsight.com}}
\date{}

\begin{document}
\maketitle

\begin{abstract}
The accuracy reported for a retrieval-augmented generation (RAG) or agent-memory system
can mislead when its questions are answerable without retrieval, when its judge or answer
key grades incorrectly, or when the comparison gives competing systems different token
budgets. \pg{} is an open-source audit that tests for each of these on a team's own
questions, corpus, and logs: \emph{Regime} measures accuracy without documents,
\emph{Grader Audit} compares a panel of judges and checks the answer key, and \emph{Lift}
compares the system with flat retrieval at equal tokens. We measured each diagnostic's error rates on cases with known answers. For planted differences from $-10$ to $+15$ points, when Lift declared one system more accurate, it was the correct one; with 200 questions it detected a 10-point gain in 97\% to 100\% of replicates, and falsely found equivalence in 0.5\%. The answer-key auditor flagged all 30 keys with planted errors, but half or more of its flags on real keys were false, so a person must review them.

An audit of Mem0 on 400 LoCoMo questions shows how much these choices matter. At equal
evidence tokens, Mem0's memories were 14 to 16 points more accurate than flat retrieval; once the baselines also received the tokens that Mem0 spent building its memory, flat retrieval was 6 to 7 points more accurate. With every question removed whose key our
review or an independent audit of LoCoMo found wrong, flat retrieval still led by 5.2
points, short of significance under the majority grades. A strict judge, applied to every system alike, cut Mem0's lead by about half,
and on the first 120 questions it left the comparison unresolved. Who grades can change
the size of a reported difference, and which tokens count can reverse its direction.
\pg{} reports these effects with measured error rates, so a team can judge whether the
added complexity of a retrieval or memory architecture improves accuracy.
\end{abstract}

\section{Introduction}
\label{sec:intro}

An accuracy figure for a RAG or agent-memory system is the share of the system's answers
on one question set that a judge accepted. Buyers, reviewers, and engineering teams often
read it as a broader claim: that the system retrieves the information its users need more
accurately than the alternatives. This reading is valid only when the questions require
retrieval, the judge and the answer key grade correctly, and the system is more accurate
than simpler alternatives at the same cost.

\textbf{The questions may not require retrieval.} If a reader model answers a question
correctly without documents, a correct answer with documents is weak evidence of retrieval.
Question sets drawn from widely published material can consist largely of such questions.
In our experiments, a frontier model answered 78\% to 90\% of a BioASQ sample correctly
without documents (Section~\ref{sec:regime}).

\textbf{The judge and the answer key may grade incorrectly.} LLM judges disagree on
identical answers \citep{llm-judge} (Section~\ref{sec:ev}). On LoCoMo, changing only the
judge moves a score by up to 7.2 points, changing only the answer prompt moves it by up
to 9.3, and a change of answer model reduces one memory system's lead to a tie
\citep{locomo-score}. Answer keys also contain errors and ambiguities that can change
grades (Section~\ref{sec:ev}).

\textbf{A simpler system may be as accurate at the same cost.} In several studies, flat
retrieval matched or exceeded the accuracy of structured memory systems
\citep{stronger-baselines,beyond-leaderboards,complex-memory}, including the two studies
that gave every system an equal amount of context
\citep{stronger-baselines,beyond-leaderboards}.

Each of these results comes from a single study on public benchmarks. A team checking its
own evaluation needs a procedure that runs on its own logs and corpus, reports a clear
finding, and comes with a known error rate. We built such a procedure and measured its error rates on cases with known answers. This paper contributes:

\begin{enumerate}
\item \pg{}, an open-source audit tool built from the Regime, Grader Audit, and Lift
  diagnostics (Section~\ref{sec:method}). Each diagnostic returns one or more findings,
  each with a status of \emph{action}, \emph{no action}, or \emph{inconclusive}, its
  method, its limitations, and a command that reproduces it, and \pg{} writes the findings
  of a run to Markdown and JSON reports. Lift, the budget-matched comparison, sets each
  question's token budget from the evidence that the client's system retrieved for it,
  counts the tokens of extra model calls in separate tiers, and restricts the baselines to
  the documents that the client's system could search.
\item Measured error rates for every diagnostic on cases with known answers
  (Sections~\ref{sec:bm}--\ref{sec:regime}). We calibrated Lift on simulated clients and
  planted effect sizes, the answer-key auditor on planted key errors, the judges against
  reference labels, and the regime label with a sampling analysis.
\item Lessons for audits of this kind. With a reader that writes long answers, a strict
  judge raised the sample size needed to resolve a 10-point difference from 100--200
  questions to 200--400, and every verdict kept its direction. The choice of judge moved
  the accuracy of identical answers by 10 points. An equivalence rule that compares the
  system only with the baseline that scored highest in the sample returned more false findings of equivalence than a rule that compares it with every baseline. An answer-key
  auditor can apply a textbook definition, whereas a field may follow its own
  convention, so a domain reviewer must decide which of its flags are defects.
\item An audit of Mem0 on 400 LoCoMo questions (Section~\ref{sec:mem0}) that ran the ingest tier on a real system. Under the majority grades, Mem0's memories were 14 to 16 points more accurate than flat retrieval at equal evidence tokens, and flat retrieval was 6 to 7 points more accurate than Mem0 once the baselines also received the tokens that Mem0 spent on its memory; both results kept their direction when we resampled whole conversations and when we removed the questions with defective keys, although the ingest-tier difference fell short of significance after the widest removal. A judge that the client and the baselines share can still change
  the verdict when the arms answer in different styles. On the first 120 questions, a
  strict judge changed the evidence-tier verdict, the Grader Audit caught the
  disagreement, and eight of the nine judges that we tested gave the majority's verdict
  when grading alone; on all 400 questions, the strict judge cut Mem0's lead by about half, and
  the verdict held.
\end{enumerate}

\section{Related Work}
\label{sec:related}

\paragraph{Budget-matched baselines.} \citet{stronger-baselines} compare retrieval that
keeps the retrieved passages in document order (DOS RAG) with ReadAgent and RAPTOR at
reader budgets from 500 to 40K tokens. DOS RAG is more accurate than RAPTOR at every
budget on all three benchmarks. It matches or exceeds ReadAgent once its budget reaches 4K to 10K tokens, depending on
the benchmark and the reader, while ReadAgent itself uses 4K to 86K tokens.
\citet{beyond-leaderboards} match the characters that each system retrieves per query and
find that the lead of one graph-memory system depended on up to 2.6 million characters of
context per query. \citet{complex-memory} find that a plain RAG pipeline
ranks first among the compared memory systems in six of seven combinations of benchmark and model.
\citet{budgetbench} match the input tokens of each model call, and \citet{cora-bench}
compare context selectors at shared budgets. \citet{memdelta} reports the cost of
writing to memory together with no-context and random-chunk controls and McNemar tests. These
studies compare systems on public benchmarks. \pg{} adopts their baselines and adds what
an audit of a team's own system needs: per-question budgets set from the team's logs,
separate tiers for the extra model calls of query rewriting and memory construction, and
a measured error rate for every verdict.

\paragraph{Closed-book filtering.} \citet{rag-stress} compute their misleading-rate metric
only on questions that the model answers correctly without evidence, and \citet{recon}
remove the questions that at least two of three models answer closed-book before they
benchmark memory systems. Our regime diagnostic applies the same test to a client's
question set, labels the set, and writes the questions that the reader answered incorrectly without
documents to a separate file.

\paragraph{Judge and answer-key reliability.} \citet{llm-judge} report position,
verbosity, and self-preference biases in LLM judges, along with disagreement between LLM judges
and human graders. \citet{dark-current} show with stratified null and utility tests that
a judge can pass one test of reliability and fail the other. Studies of memory benchmarks
have also changed the grading setup for every system at once and compared the resulting
scores. On LoCoMo, \citet{locomo-score} show that the answer model, the answer prompt, and
the judge each change scores, and that a change of answer model reduces one memory
system's lead to a tie. \citet{who-judges} regrades 47,253 published answers from ten
memory products and nine baselines under 15 combinations of OpenAI judge model and prompt
on LoCoMo and 20 on LongMemEval-S; the prompt accounts for 91\% of the variance in a set's
accuracy on LoCoMo and 76\% on LongMemEval-S, and the first-ranked product on LoCoMo
changes with the combination. These studies change the grading of every system together. Our Mem0 audit holds the
reader and the judge fixed in every arm, and the shared judge still biased the comparison,
because the arms answered in different styles. One strict judge changed
a budget-matched verdict on 120 questions and cut Mem0's lead by about half on 400. To
detect such effects, \pg{} combines a judge panel drawn from several providers with an
answer-key auditor and a human review queue, and we measured the judges' error rates against reference labels and the auditor's recall on planted key errors.
An independent audit of LoCoMo \citep{locomo-audit} checks every key in categories 1 to 4
against its cited turns with Claude Opus 4.6, searches the whole conversation when that
check fails, and reports, with human review, 99 keys out of 1,540 (6.4\%) whose errors
change a score, 24 of them attributing a statement to the wrong speaker, and 57 further
keys whose only error is the cited turn. That audit corrects the benchmark; our Mem0 audit
measures how far such keys can change a budget-matched verdict (Section~\ref{sec:mem0}).

\paragraph{Evaluation toolkits.} RAGAS \citep{ragas}, ARES \citep{ares}, TruLens
\citep{trulens}, and DeepEval \citep{deepeval} score context relevance, faithfulness, and
answer relevance, and each of them can score rows of questions, contexts, and answers
that an external system produced. TruLens also combines the scores of a jury of LLM
judges, showing each juror's score, and guides the user in aligning a judge with human
labels \citep{trulens}; ARES reports the accuracy of a judge against a labeled validation
set \citep{ares}. \pg{} adds tests that we could not find in the documentation of the
four toolkits on 1 December 2026 \citep{ragas-docs,ares-repo,trulens,deepeval}: a
comparison with a baseline retriever at a matched token budget, a closed-book condition
that tests whether the questions require retrieval, and a check for errors in reference
answers.

\section{ProvGauge}
\label{sec:method}

\pg{} reads a client's question set as JSONL, one row per question, with the question, a
reference answer, and the system's answer. For Lift, a row also contains the passages that
the system retrieved and, optionally, a trace of the tokens used by the system's extra
model calls. \pg{} calls a reader model and a judge through provider adapters (Anthropic,
any OpenAI-compatible endpoint, and an offline mock). It stops a run when spending on
priced models reaches a cap that the user sets, checkpoints each call so that an
interrupted run resumes without repeating paid calls, and writes Markdown and JSON
reports that record the SHA-256 hash of every input. When a diagnostic fails to find a
problem, the report states this with the status \emph{no action}, so a passing check is as
visible as a failing one. \pg{} counts failed calls and excludes them from each rate, so
a failed call never counts as a wrong answer. \pg{} writes a report only when a run
completes, and it never substitutes a fallback model for a model that fails.

\subsection{Regime: does the question set require retrieval?}

The reader model answers each question without documents, and a judge grades the answers.
Abstentions count as incorrect without a judge call, so they stay in the denominator of
the accuracy. An answer is an abstention if it begins with a bare decline (``I don't
know.'') or is a short answer (15 words or fewer) that contains a decline phrase. A
qualified first sentence (``I don't know the exact figures.'') does not make an answer an
abstention, because these responses often provide an answer at the end. Every diagnostic uses this rule.
The Regime and Grader Audit runs on BioASQ and PMC (Sections~\ref{sec:ev}
and~\ref{sec:regime}, 20--21 November 2026) used an earlier rule that also treated a
qualified first sentence as a decline; applying the current rule to those saved
answers changed two of them and left every regime label in place. All Lift runs and all
runs on Mem0 used the current rule, and applying it to their saved answers left every grade unchanged.

\pg{} assigns the label from the accuracy without documents and its Wilson interval:
\textsc{instance-specific} below 15\%, \textsc{mixed} from 15\% up to 50\%, and
\textsc{parametric-friendly} at 50\% or more. When the interval contains a threshold, the
report marks the label as uncertain. \pg{} writes the questions that the reader answered
incorrectly without documents to a separate file. The client can then report accuracy on
these questions alone, where a correct answer from this reader depends on retrieval.

\subsection{Grader Audit: are the judge and the answer key reliable?}

A panel of judges, preferably from different providers (the report flags a shared
provider), grades the same saved answers.
The report gives the accuracy under each judge, the spread across judges, and pairwise
Cohen's $\kappa$. An auditor model labels each reference answer \textsc{ok},
\textsc{wrong}, \textsc{ambiguous}, or \textsc{unsupported}, based on the evidence
supplied with the question. The auditor sees only the question, the reference answers,
and the evidence; it never sees the system's answer, so a team can audit the answer key
before any system exists. \pg{} adds to a review queue every row on which the judges
disagree or the auditor flags the key, so that a person can grade the answer or correct
the key.

\subsection{Lift: does the system beat flat retrieval at equal tokens?}

For each question, the token budget equals the number of tokens in the evidence that the
client's system retrieved, formatted as the reader receives it. \pg{} counts these tokens
with the reader model's token-counting endpoint when the provider offers one, and
subtracts the tokens of the prompt framing; otherwise, it estimates the count from the
number of characters. \pg{} ranks the passages of the client's corpus with BM25 ($k_1 =
1.2$, $b = 0.75$) and fills the budget with whole passages in rank order (\emph{bm25}).
Following DOS RAG \citep{stronger-baselines}, it also gives the reader the same passages
in corpus order (\emph{doc\_order}). An optional per-question \texttt{corpus\_scope}
restricts the baselines to the documents that the client's system could search, such as
the history of one user. Every arm uses the same reader prompt and the same judge. The
arms are the client's evidence, given to the same reader; the two baselines; an empty
context (\emph{closed\_book}); and random passages at the same budget (\emph{random}).

The \emph{evidence} tier compares the client with each baseline at the client's evidence
budget. The \emph{query} tier adds to the baselines' budget the tokens of the client's
model calls at query time (query rewriting and reranking), and the \emph{ingest} tier
adds the amortized tokens of its model calls at ingest time (memory construction). \pg{}
runs these tiers only when every row includes the matching trace fields. For each
comparison, it computes an exact McNemar test and a paired 95\% score interval on the
accuracy difference \citep{tango}. We use the score interval because it keeps close to its
nominal coverage when few questions are discordant, that is, when few questions have
exactly one arm that answers correctly (a discordant pair, in the terminology of the
McNemar test) \citep{fagerland}. A
percentile bootstrap, a common alternative, falls short here. With 2 of 120
questions in the client's favor and 0 against it, its upper bound is 4.2 points, yet a
true gain of 5 points produces such a sample in 5.8\% of draws. The Holm adjustment covers
every comparison of the client with a baseline in every tier that the run includes, which means the \emph{bm25} and
\emph{doc\_order} comparisons when only the evidence tier runs, as in the calibration
experiments. The closed-book and random arms are controls and stay out of every test.
Lift applies these rules in order:
\begin{itemize}
\item fewer than 100 questions: \emph{inconclusive};
\item any baseline significantly more accurate than the client: \emph{action}
  (``flat retrieval beats the system'');
\item the client significantly more accurate than every baseline: \emph{no action}
  (``system beats flat retrieval'');
\item the upper bound of the interval strictly below a 5-point margin against
  \emph{every} baseline: \emph{action} (``no measurable advantage'');
\item otherwise: \emph{inconclusive} (``difference not resolved''), reported with the
  minimum detectable effect at 80\% power and the baselines that left the result open.
  The Holm-adjusted McNemar test alone decides whether the client or a baseline is more accurate; an interval that excludes
  zero is not enough.
\end{itemize}

We ran every diagnostic with \pg{}. The calibration
analyses, the regrades, and the judge sweep use scripts in the repository's
\texttt{experiments} directory that call \pg{}'s judges, statistics, and providers.

\section{Calibrating Lift}
\label{sec:bm}

\subsection{Setup}

\paragraph{Corpora.} \emph{PMC case reports}: 2,235 paragraphs from 133 open-access case
reports published from 2024 to 2026, with 120 questions (sampled with seed 0), each with
an answer span inside one paragraph. Claude Opus 4.7 wrote the questions and anchored each
question to a verbatim span of its report. \emph{LoCoMo} \citep{locomo}: 5,882 dialogue
turns from 10 long conversations, each turn formatted as ``[session date] Speaker: text'',
with 120 single-hop and temporal questions, each of which cites exactly one evidence turn.
We set the \texttt{corpus\_scope} of each LoCoMo question to its own conversation, because
a memory system searches only the history of the current user.

\paragraph{Simulated clients.} We simulated clients whose correct verdicts are known. The
\emph{oracle} client retrieves the passage that contains the answer (correct verdict:
``system beats flat retrieval''). The \emph{distractor} client retrieves two passages from the same
document that do not contain the answer (correct verdict: ``flat retrieval beats the system''). The
\emph{BM25-as-client} retrieves the top three passages that BM25 ranks, so its true
difference from the BM25 baseline is close to zero, and any directional verdict for it is
a false positive.

\paragraph{Models.} The readers are Claude Sonnet 5.5 and GPT-6.2 Sol. GPT-6.2 Sol lacks a
token-counting endpoint, so in the cells with Sol as the reader (a cell is one combination
of corpus and reader) \pg{} used the character estimate for both
the client and the baselines. \pg{} sends a reader only its prompt, without temperature,
effort, or other sampling parameters, so both readers ran at their providers' default
settings, and their answers vary between calls. Claude Haiku 5.5 graded every run.
Because Haiku marked many correct answers incorrect (Section~\ref{sec:strict}), we
regraded the saved answers without new reader calls: GPT-5-mini graded every answer that
Haiku had graded, with the same judge prompt, and Claude Opus 5.5 graded each answer on
which the two disagreed, with the same prompt. The final grade is the majority of the
three. Declines stay incorrect without a judge call; we call the remaining answers
\emph{graded answers}. Most declines came from the closed-book and random arms, so a run of 600 answers (120 questions in five arms) had 121 to 341 graded answers. Results in
this section use the majority grades unless a passage names Haiku;
Section~\ref{sec:strict} compares the two. Appendix~\ref{app:models} lists the model
identifiers and run dates.

\begin{table}[t]
\centering
\small
\begin{tabular}{llccccl}
\toprule
Corpus & Reader & Client type & Client acc. & BM25 & Doc order & Verdict \\
\midrule
PMC & Sonnet 5.5 & oracle & 99 & 71 & 72 & system beats flat \\
PMC & Sonnet 5.5 & distractor & 0 & 59 & 59 & flat beats system \\
PMC & Sonnet 5.5 & BM25 & 82 & 80 & 80 & difference not resolved \\
PMC & Sol & oracle & 100 & 76 & 76 & system beats flat \\
PMC & Sol & distractor & 1 & 63 & 65 & flat beats system \\
PMC & Sol & BM25 & 83 & 83 & 83 & no measurable advantage \\
LoCoMo & Sonnet 5.5 & oracle & 84 & 27 & 26 & system beats flat \\
LoCoMo & Sonnet 5.5 & distractor & 0 & 34 & 36 & flat beats system \\
LoCoMo & Sonnet 5.5 & BM25 & 50 & 48 & 50 & difference not resolved \\
LoCoMo & Sol & oracle & 89 & 42 & 41 & system beats flat \\
LoCoMo & Sol & distractor & 0 & 37 & 37 & flat beats system \\
LoCoMo & Sol & BM25 & 52 & 51 & 51 & difference not resolved \\
\bottomrule
\end{tabular}
\caption{Lift on simulated clients (the calibration grid): the accuracy (\%) of each arm and the evidence-tier
verdict, with 120 questions per row, under the majority grades. The closed-book and
random-passage arms scored 0--2.5\% in every row. ``System beats flat'' is ``system beats
flat retrieval'', and ``flat beats system'' is ``flat retrieval beats the system''.}
\label{tab:grid}
\end{table}

\subsection{Lift returned the intended verdict for the oracle and distractor clients}

Nine of the 12 verdicts in Table~\ref{tab:grid} matched the intended verdict. The other three were the BM25-as-client runs on PMC with Sonnet and on LoCoMo with both readers, and Lift returned ``difference not resolved'' for each, which leaves the direction open. Against
at least one baseline, the upper bound of each interval reached the margin: $+5.9$ points
for PMC with Sonnet, $+7.6$ for LoCoMo with Sonnet, and $+5.2$ for LoCoMo with Sol. In these runs the client and the baselines disagreed on few questions, and the score interval still included a 5-point gain. The closed-book and random arms scored 0--2.5\%, which shows that the readers cannot answer these questions from their training data or from arbitrary passages.
All 12 runs completed without a failed call, and in 1,000 bootstrap resamples of the
questions, the oracle and distractor verdicts held in every resample in all four cells.

\subsection{Planted effects never produced a verdict in the wrong direction}

In the grid, the oracle and distractor clients differed from flat retrieval by 24 to 64
points. An audit of a real system has to resolve much smaller differences, so we constructed mixed clients, each with a planted difference of known size. On a chosen
fraction of the questions, the answers of every arm came from the oracle run, which planted a gain, or from the distractor run, which planted a loss; on the remaining questions, the answers of every arm came from the BM25-as-client run. Each question kept its own budget and baselines, so the mixing changed only the true accuracy difference. We treated the 120 questions as the population. Each replicate drew a new assignment of scenarios to questions and a sample of $n$ questions with replacement, then recomputed the verdict with Lift's decision code. The analysis reused saved model outputs, without new model calls, and ran 200 replicates per condition.

\begin{table}[t]
\centering
\small
\begin{tabular}{lcccc}
\toprule
Cell & Planted gain & $n=100$ & $n=200$ & $n=400$ \\
\midrule
PMC, Sonnet 5.5 & $+10$ & 80 & 99 & 100 \\
PMC, Sol & $+10$ & 80 & 99 & 100 \\
LoCoMo, Sonnet 5.5 & $+10$ & 77 & 97 & 100 \\
LoCoMo, Sol & $+10$ & 82 & 100 & 100 \\
\midrule
PMC, Sonnet 5.5 & $+5$ & 27 & 74 & 96 \\
PMC, Sol & $+5$ & 31 & 71 & 95 \\
LoCoMo, Sonnet 5.5 & $+5$ & 24 & 62 & 82 \\
LoCoMo, Sol & $+5$ & 25 & 71 & 92 \\
\bottomrule
\end{tabular}
\caption{Detection rate for planted gains in accuracy points: the percentage of 200
replicates on which Lift returned ``system beats flat retrieval'', under the majority grades.}
\label{tab:curve}
\end{table}

\begin{figure}[t]
\centering
\includegraphics[width=\linewidth]{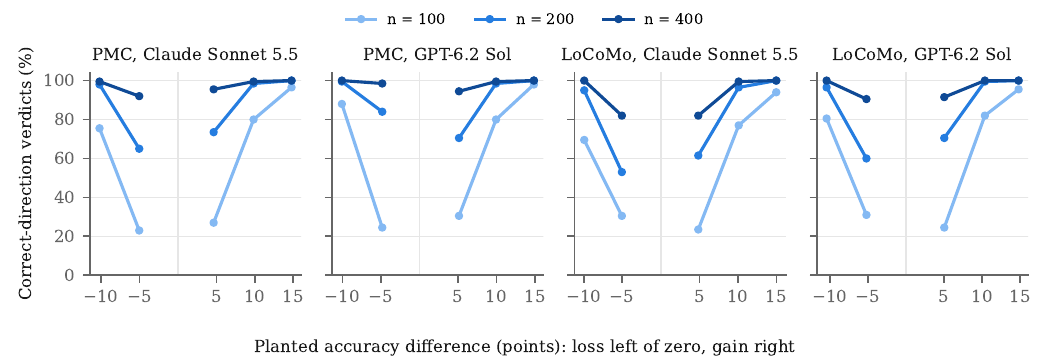}
\caption{The share of 200 replicates on which Lift returned the verdict in the planted
direction (``flat retrieval beats the system'' for a loss, ``system beats flat retrieval''
for a gain), by sample
size, under the majority grades. On the remaining replicates, Lift returned ``no measurable advantage'' or ``difference not resolved''; it never returned the opposite direction.}
\label{fig:curve}
\end{figure}

Table~\ref{tab:curve} and Figure~\ref{fig:curve} report the detection rates. For planted
effects from $-10$ to $+15$ points, at all three sample sizes and in all four cells, every
directional verdict pointed in the planted direction. In the zero-difference condition, a directional verdict occurred in at most 3.5\% of the replicates in three of the four cells;
in the cell with 3.5\% (LoCoMo, Sol), the true difference was $+0.8$ points. In the fourth
cell (PMC, Sonnet), the BM25-as-client was 1.7 points more accurate than both baselines in the population, and the arms differed on only 2 of the 120 questions, both in the client's favor. Lift detected this gain in 0\%, 2.5\%, and 44.5\% of the replicates at 100, 200,
and 400 questions. These verdicts are correct for the population, although the gain lies
below the 5-point margin. The decision rule returns ``system beats flat retrieval'' for any
significant gain, so a reader of the report should compare the interval with the margin
before treating such a gain as material.

\subsection{The required sample size depended on the judge more than on the reader}

In the BM25-as-client scenario, the client and BM25 arms gave the reader nearly identical passages, so disagreement between the two arms measures how much the reader and the judge
vary on the same input. Under the majority grades, 2 of 120 questions (PMC) and 5 of 120
(LoCoMo) were discordant with Sonnet 5.5 as the reader, and 0 and 3 with Sol. To detect a 10-point
gain with at least 80\% power, an audit required 100 questions in three cells and 200
questions in the fourth (LoCoMo with Sonnet, 77\% at 100 questions), with either reader
(Table~\ref{tab:curve}). A 5-point gain required 400 questions in every cell. With 400 questions and a zero difference, Lift returned ``no measurable advantage'' in 96--100\% of
the replicates in the Sol cells and in 55.5--60\% in the Sonnet cells.

Under Haiku's grades, the two readers differed more. With Sonnet as the reader, 10 (PMC)
and 11 (LoCoMo) questions were discordant, and a 10-point gain required 200 to 400 questions
with Sonnet against 100 to 200 with Sol (Section~\ref{sec:strict}). Haiku graded short answers that repeat verbatim across arms consistently: of 635 sets of identical answers that occurred in more than one arm, 5 received inconsistent grades. These answers are short
(median 35 characters, against 62 for all graded answers in the calibration grid), and the
consistency failed to carry over to longer answers: on Mem0's answers (median 146
characters), a second Haiku call changed 10 of 115 verdicts (Section~\ref{sec:mem0}). The
discordant questions in the grid came from answers with the same content in different
wording. On
9 of the 11 LoCoMo questions that were discordant under Haiku, Haiku had accepted Sonnet's
answer in one arm and rejected it in the other, and the majority grades accepted both; the majority grades made 3 other questions discordant. Sonnet wrote longer, more qualified answers than Sol, so a strict judge made more questions discordant in Sonnet's runs. Because the
power of the McNemar test depends on the number of discordant questions, \pg{} reports
with every finding the minimum detectable effect computed from the observed number of discordant questions.
The Sonnet and Sol cells also differed in how \pg{} counted tokens (Anthropic's
token-counting endpoint for Sonnet, the character estimate for Sol) and in the accuracy of
the two readers. Each of these differences can change the number of questions that Lift needs, and a grid with two
readers is too small to measure their separate effects. A grid with more readers, some of
whose providers offer token counting, could separate them.

\subsection{Choosing the comparison baseline after observing the data increases findings of equivalence}
\label{sec:selection}

Our initial rule for ``no measurable advantage'' compared the client only with the
baseline that had the highest accuracy in the sample. That baseline gives the smallest
difference, and with it the comparison most favorable to a finding of equivalence, and
chance variation in the accuracy of the baselines decides which baseline the rule uses.
The current rule requires the upper bound of the interval to lie below the margin against
every baseline. We applied both rules to the same replicates. In the condition with a
planted gain at the 5-point margin, each replicate drew its own mix of client answers, so the true gain of the client over each baseline varied around 5 points. A finding of
``no measurable advantage'' is an error when the true gain over at least one baseline
reaches the margin, as it did in 113 to 190 of the 200 replicates of each condition.
On these replicates, across the four cells and three sample sizes, the current rule
returned the finding in 0--1.4\% of replicates (8 of 1,731 in total, 0.5\%), and the
initial rule in 0--7.9\% (44 of 1,731, 2.5\%). Under Haiku's grades, the rates were 0.6\%
(11 of 1,896) and 3.6\% (69 of 1,896). For the current rule, an error requires the upper
bound of a 95\% interval to fall below the true gain, so the nominal error rate is at
most 2.5\%; the highest observed rate (3 of 148 replicates, under Haiku's grades) is
consistent with that bound. On the other replicates, the true gain over every baseline lay below the margin, and the finding was correct. The current rule returned the equivalence finding less often when the true difference was zero: at 200 questions, it did so in 26.5--94\% of the
replicates across the four cells, against 79.5--100\% for the initial rule. On the
remaining replicates, the current rule returned ``difference not resolved'' or, in the PMC cell with Sonnet, detected the 1.7-point gain.

\subsection{A strict judge lowered the power of Lift when every arm answered in the same style}
\label{sec:strict}

With the oracle passage on LoCoMo, Sonnet answered 66\% of the questions correctly under Haiku's grades and Sol 86\%. Sonnet's answers averaged 135 characters and Sol's averaged 46, and Sonnet's answers often added qualifications (``the document doesn't say who `she' is'')
or gave date ranges for temporal questions. Haiku marked 31 of Sonnet's oracle answers incorrect and 10 of Sol's, and Sonnet abstained on 10 questions. Many of the answers marked incorrect contained the reference answer.

Across the 12 runs, Haiku and GPT-5-mini disagreed on 249 graded answers, and Haiku had
marked the answer incorrect in 232 of them. The disagreements concentrated in the Sonnet runs: 119 of 554 graded answers on LoCoMo and 73 of 826 on PMC, against 55 of 625 and 2
of 862 in the Sol runs. Under the majority grades, Sonnet's accuracy with the oracle
passage rose from 66\% to 84\% on LoCoMo and from 94\% to 99\% on PMC, and Sol's rose from 86\% to 89\% on LoCoMo and stayed at 100\% on PMC.

Haiku's grades gave the same 12 verdicts as the majority grades, so Lift returned the intended verdict for 9 of the 12 clients under both, and Haiku's grades also never produced a wrong-direction verdict in any replicate. The strict grades reduced power in the Sonnet
cells. At 100 questions,
the detection rate for a planted 10-point gain was 56\% under Haiku and 80\% under the
majority on PMC, and 51\% and 77\% on LoCoMo; for a 15-point gain on LoCoMo, it was 82\%
and 94\%. In the Sol cells, the rates for a 10-point gain at 100 questions were 80\% under
both sets of grades on PMC, and 78\% and 82\% on LoCoMo.

In these experiments the client and the baselines gave the reader passages of the same kind, so the reader answered in a similar style in every arm, and the strict judge lowered the accuracy of every arm by similar amounts. Section~\ref{sec:mem0} reports an audit in
which the arms answered in different styles and the strict judge changed the verdict on
120 questions. For this reason, \pg{} names the reader and the judge in every report, and we recommend that
a team run the Grader Audit on a judge before relying on a Lift verdict that the judge's
grades produced.

\section{Calibrating Grader Audit}
\label{sec:ev}

\paragraph{Setup.} Claude Sonnet 5.5 answered 100 BioASQ factoid questions \citep{bioasq}
without documents, and three judges graded the saved answers: Claude Haiku 5.5,
GPT-5-mini, and Gemini 3.8 Flash. Claude Opus 5.5 produced the reference labels. For the
22 rows on which the judges disagreed or the auditor flagged the key, Opus drafted a
verdict, and we reviewed the drafts and accepted all 22 unchanged. For the
other 78 rows, where all three judges agreed and the auditor left the key unflagged, Opus
performed a spot check, which agreed with the panel on 77 rows. On the remaining row, the
panel had not graded the answer, because the abstention rule in use at the time treated
its hedged first sentence (``I don't know the exact figures.'') as a decline. The rest of the answer matched the key, so we set the label from the spot check and marked the answer correct; this label rests on the Opus spot check alone. Table~\ref{tab:judges} counts this row as an
error of the abstention rule, separately from the judges' errors. In the strict-judge
screen of Section~\ref{sec:mem0}, which used the current rule, Gemini 3.8 Flash and five of
the other six judges accepted this answer. When we regraded it under the current rule with
the panel of Table~\ref{tab:judges}, Gemini 3.8 Flash accepted it and Haiku rejected it;
GPT-5-mini, which OpenAI had retired by then, was left out of this regrade. The screen made
new judge calls, so its counts also vary from call to call: Gemini 3.8 Flash made 1 strict and 2 lenient errors in the
screen, against 1 and 0 in Table~\ref{tab:judges}. The labels are therefore a judgment of
Claude Opus 5.5 with partial human review, without adjudication by an independent expert.
Because Opus also drafted the labels, the judge error rates partly measure agreement with
that model. We discuss the consequences in Section~\ref{sec:limits}.

\begin{table}[t]
\centering
\small
\begin{tabular}{lcccc}
\toprule
Judge & Reported acc. & Errors (95\% CI) & Strict / lenient & $\kappa$ vs.\ labels \\
\midrule
Claude Haiku 5.5 & 78\% & 11 (6--19) & 11 / 0 & 0.59 \\
GPT-5-mini & 87\% & 4 (2--10) & 3 / 1 & 0.80 \\
Gemini 3.8 Flash & 88\% & 1 (0--6) & 1 / 0 & 0.95 \\
Majority of three & 86\% & 3 (1--9) & 3 / 0 & 0.85 \\
Abstention rule & & 1 & 1 / 0 & \\
\bottomrule
\end{tabular}
\caption{Judge errors on 100 saved BioASQ answers against the reference labels (accuracy
under the reference labels: 90\%). A strict error is a correct answer that the judge
marked incorrect; a lenient error is an incorrect answer that the judge marked correct.
The judges' errors and $\kappa$ cover the 99 answers that reached them. The earlier
abstention rule declined one correct answer before any judge graded it; the last row
counts that error of the abstention rule, which lowers every judge's reported accuracy by one point.}
\label{tab:judges}
\end{table}

\paragraph{Judges.} On identical answers, accuracy ranged from 78\% under Haiku to 88\%
under Gemini (Table~\ref{tab:judges}). Nearly all errors were strict errors, in which the judge marked a correct answer incorrect. For example, Haiku rejected ``DPP-4 inhibitors''
for a question whose key lists the gliptins. When Haiku graded the answers a second time, it repeated its own verdict on 98 of 100 answers, so its strictness is systematic. The
majority vote of the three judges made fewer errors than the weakest judge and more than
the strongest. Haiku's strictness is uncommon among the judges that we tested: each of
seven further judges from OpenAI and Google rejected at most 3 of the 90 correct answers
(Section~\ref{sec:mem0}). A single strict judge can change a Lift verdict on a small
sample (Section~\ref{sec:mem0}), so a team that relies on one judge should check it with
the Grader Audit first.

\paragraph{Answer-key auditor, natural keys.} On the 100 original keys, the auditor
(Claude Opus 5.5) flagged 16. Our review confirmed 8 of them as defects: the single
\textsc{wrong} flag and 7 of the 13 \textsc{ambiguous} flags. We found the keys sound
for the other 6 \textsc{ambiguous} flags and for both \textsc{unsupported} flags, which
resulted from incomplete evidence snippets. We reviewed only the rows in the review
queue. The other 78 rows, where the judges agreed and the auditor left the key unflagged,
received only the Opus spot check, which found every one of those keys good enough to
leave its grade unchanged, and we treated these keys as sound. On this basis, the auditor falsely flagged 8 of 92 sound keys (8.7\%, 95\% CI 4.5--16.2\%). Two of the confirmed defects changed the majority grade. Every defect that the review of the queued rows found
had also been flagged by the auditor.

\paragraph{Answer-key auditor, planted errors.} To measure recall, we planted errors in 30 of
the 84 keys that the first audit labeled \textsc{ok}, in a copy of the question set. We replaced 13 keys with the reference answer of another question, whose own key stayed unchanged; we replaced 11 keys with a plausible term from the question's own evidence; and
we altered a number in 6 keys. The auditor flagged all 30 (95\% CI 89--100\%) and labeled 28 of
them \textsc{wrong} and 2 \textsc{ambiguous}. Of the 54 unaltered keys that passed the
first audit, it flagged 1 (1.9\%, CI 0.3--9.8\%), and it flagged all 16 keys from the first
audit again, including the 8 false flags. The rate of 1 in 54 applies to keys that had
already passed one audit; on unscreened keys, the false-flag rate is the 8 of 92 above,
and a rerun repeated those flags. The auditor never reads the system's answers, so these
rates also apply to an audit of the answer key that runs before any system exists.

The false flag on the rerun concerns a question about the incidence of oculopharyngeal
muscular dystrophy whose key gives a prevalence figure. By convention, the literature on
this condition reports prevalence in place of incidence. The auditor's instructions use
this exact distinction as an example of an ambiguous key, and the auditor applied the
textbook definition where the field follows its own convention. We left the instructions
unchanged and report the false flag. The auditor flagged all 30 planted errors, and half of its flags on natural keys were
false (8 of 16 on BioASQ), so a domain reviewer must decide which of its flags are defects.
For this reason, the review queue is part of the method.

\section{Calibrating the Regime Label}
\label{sec:regime}

On BioASQ, Sonnet 5.5 answered 78\% (95\% CI 69--85\%) of the questions correctly without
documents under the Haiku judge, 86\% under GPT-5-mini, and 90\% under Gemini 3.8 Flash,
and the label was \textsc{parametric-friendly} under all three judges. Each of these runs
collected new answers from Sonnet, so these accuracies differ from those in
Table~\ref{tab:judges}, where all three judges graded one saved set of answers. On the
PMC case reports, Sonnet answered 0--2\% of the questions correctly under all three judges
(\textsc{instance-specific}). The two PMC questions that the judges graded correct ask for
standard drug doses that do not depend on the case.

Near a threshold, sampling error can change the label. To measure the sampling error
alone, we simulated draws of $n$ questions from populations whose accuracy without documents
lies on either side of each threshold, using the saved grades of each judge (2,000
replicates per condition). For $n$ from 50 to 400, the label was wrong in 12--44\% of the
replicates when the population accuracy lies two points from a threshold, and in at most
28\% when it lies five points from a threshold. In nearly all of these replicates, the Wilson interval contained the threshold and the report marked the label as uncertain. A wrong label without that warning occurred in at most 2.4\% of the replicates in any
condition. This analysis assumes that the grading is correct, and the judge error rates
of Section~\ref{sec:ev} apply in addition.

\section{Auditing an Open-Source Memory System}
\label{sec:mem0}

\paragraph{Setup.} We applied Regime, Grader Audit, and Lift to Mem0 \citep{mem0}, an
open-source memory system for agents (version 2.2.1, Apache-2.0), on the 120 LoCoMo
questions of Section~\ref{sec:bm}, and then extended Lift and the majority regrade to 400
questions to narrow the intervals. The 280 added questions are a
random sample, drawn by the rule of Section~\ref{sec:bm}, of the 955 qualifying questions
that the first sample left out, so the 400 questions are a random sample of the 1,075
qualifying questions. Mem0 ran with its default models: GPT-5-mini extracted facts from the conversation, and text-embedding-3-small embedded them in a local vector
store. Mem0 2.2.1 sends GPT-5-mini a temperature of 0.1, which the OpenAI API rejects for
this model, so we marked the model as a reasoning model in Mem0's configuration, after
which Mem0 omitted the sampling parameter. We added the turns of each conversation to one
memory per conversation, two turns per call and in conversation order, in the format of
Section~\ref{sec:bm}, so that Mem0 received the session dates. Mem0 stored 7,193 memories
from the 5,882 turns. This setup differs from a production deployment in that the
open-source release rejects a message timestamp, which leaves the session date in each
turn as Mem0's only record of when the conversation took place, and in that both speakers reached Mem0 in the user role. For each question, Mem0's search returned the ten
highest-ranked memories of the question's conversation, and these memories were the client's evidence (666 tokens per question on average on the first 120 questions and 659
on all 400). The extension searched the memory built for the first run, so Mem0
constructed its memory only once. The reader was Sonnet 5.5 and the Lift judge was Haiku 5.5, as in the Sonnet cells of the grid.

We metered every model call that Mem0 made. Mem0's search runs without chat-model calls,
so the query tier gives the baselines the same budgets as the evidence tier. \pg{} skips
a tier whose budgets equal the evidence tier's, and we applied the Holm adjustment to the
four comparisons of the evidence and ingest tiers. For the ingest tier, we divided the
chat-model tokens of each conversation's memory construction, including reasoning tokens,
by the number of LoCoMo questions about that conversation (1,986 questions over 10 conversations, about 200 per
conversation),
because one memory serves every question. This share added 11,916 to 23,999 tokens per question, so the ingest-tier baselines received 17,573 tokens on average on the first 120
questions and 17,406 on all 400, about two thirds of the conversation. A deployment that answers more questions per
conversation spreads the same construction cost more thinly. We excluded embedding tokens, because the baselines
rank passages without model calls. Memory construction cost \$21.15 in OpenAI fees.

\begin{table}[t]
\centering
\small
\begin{tabular}{lcccc}
\toprule
 & \multicolumn{2}{c}{First 120 questions} & \multicolumn{2}{c}{All 400 questions} \\
Arm & Haiku & Majority & Haiku & Majority \\
\midrule
Mem0 (ten memories) & 54.2 & 83.3 & 56.50 & 79.00 \\
BM25, evidence tier & 46.7 & 61.7 & 50.50 & 64.75 \\
Doc order, evidence tier & 46.7 & 62.5 & 48.25 & 62.75 \\
BM25, ingest tier & 66.7 & 85.8 & 66.25 & 86.25 \\
Doc order, ingest tier & 57.5 & 84.2 & 64.25 & 85.00 \\
Closed book & 0.8 & 2.5 & 0.75 & 1.25 \\
Random passages & 1.7 & 2.5 & 1.25 & 2.75 \\
\midrule
Verdict, evidence tier & not resolved & beats flat & beats flat & beats flat \\
Verdict, ingest tier & not resolved & not resolved & flat beats & flat beats \\
\bottomrule
\end{tabular}
\caption{Lift on Mem0: accuracy (\%) of each arm under the Haiku judge and under the
majority of three judges, on the first 120 LoCoMo questions and on all 400. On 120
questions the majority is Haiku, GPT-5-mini, and Claude Opus 5.5; for 400 questions,
GPT-6.2 Sol replaces GPT-5-mini, which OpenAI had retired. Opus graded only the answers on which the first two judges disagreed. A second Haiku call on Mem0's answers changed 10 of
115 verdicts, so the Haiku columns also vary between calls. ``Beats flat'' is ``system
beats flat retrieval'', ``flat beats'' is ``flat retrieval beats the system'' (an action
verdict), and ``not resolved'' is ``difference not resolved''. The Holm adjustment covers
four comparisons.}
\label{tab:mem0}
\end{table}

\paragraph{Regime and Lift under the Haiku judge on 120 questions.} We report every
difference as Mem0's accuracy minus the baseline's. In a separate Regime run, Sonnet answered the 120
questions without documents, and Haiku graded 2.5\% of the answers correct
(\textsc{instance-specific}). The closed-book arm of the Lift run is a different set of
answers from the same reader, so its accuracy differs (Table~\ref{tab:mem0}). Under the
Haiku judge, the difference between Mem0 and the BM25 baseline at the evidence tier was $+7.5$ points (95\% CI $-3.0$ to $+18.0$), and it was not resolved. At the ingest tier, the difference was $-12.5$ points (95\% CI $-22.8$ to $-2.1$; McNemar $p = 0.028$,
Holm-adjusted $p = 0.11$), and it was again not resolved.

\paragraph{Grader Audit on 120 questions.} In new judge calls, Haiku and GPT-5-mini
graded the answers that the reader gave from Mem0's memories in the Lift run. Haiku accepted 61\% of them and
GPT-5-mini 85\% ($\kappa = 0.36$). Haiku's verdict differed from its Lift verdict on 10 of the 115 graded answers, 9 of them now correct, which is why Haiku accepted 61\% here and 54\% in Table~\ref{tab:mem0}; GPT-5-mini's verdict differed from its regrade verdict on 6.
Haiku was less consistent across calls here than on BioASQ (Section~\ref{sec:ev}), where
it repeated 98 of 100 verdicts, and than on the short answers that repeat across arms in
the grid (Section~\ref{sec:bm}). Mem0's graded answers are long (median 146 characters),
so the Haiku column of Table~\ref{tab:mem0} carries call-to-call grading noise in addition
to Haiku's strictness. On all 29 answers on which the judges disagreed, Haiku marked the
answer incorrect. In the disagreements that we inspected, the answer gave the reference answer with more detail, for example an exact date where the key gives the week. The
auditor flagged 12 of the 120 LoCoMo keys (4 \textsc{wrong}, 3 \textsc{ambiguous}, 5
\textsc{unsupported}); we report the review of these flags together with the review of the
280 added keys (Answer keys on 400 questions, below).

\paragraph{Lift under the majority grades on 120 questions.} Following the Grader Audit,
we regraded the saved answers of the Lift run with the procedure of Section~\ref{sec:bm}. GPT-5-mini and
Haiku disagreed on 149 of 547 graded answers, and Haiku had marked the answer incorrect in
140 of them. Opus agreed with GPT-5-mini on 130 of the 149. Haiku's strict grades fell
most heavily on Mem0's answers: at the evidence tier, Haiku rejected 36 of Mem0's answers
that GPT-5-mini accepted, against 19 for the BM25 baseline and 21 for the document-order
baseline. Mem0's memories state absolute dates and specific details, and the reader's
answers from these memories repeat them. Under the majority grades, the difference
between Mem0 and the BM25 baseline at the evidence tier was $+21.7$ points (95\% CI
$+12.4$ to $+31.2$), and against the document-order baseline $+20.8$ points (95\% CI
$+11.6$ to $+30.3$), with Holm-adjusted $p < 0.001$ for both, and the verdict was ``system beats flat retrieval''. On the 34 temporal questions, the accuracy was 79\% with Mem0's
memories (Wilson 95\% CI 63--90\%) and 59\% with the BM25 baseline (42--74\%); this
comparison is descriptive, without a significance test. At the ingest tier, the difference was $-2.5$ points against BM25 (95\% CI $-10.4$ to $+5.3$) and $-0.8$ points against document
order (95\% CI $-8.4$ to $+6.7$). Both upper bounds exceeded the margin, so the difference was not resolved.

\paragraph{Lift under each judge alone on 120 questions.} Only Haiku provides
evidence that a strict judge penalizes specific answers. To find a strict judge from another
provider, we screened seven judges from OpenAI and Google on the 100 labeled BioASQ
answers of Section~\ref{sec:ev}, with the rule, fixed before the run, that a judge is
strict if it rejects at least 8 of the 90 answers labeled correct. GPT-6.2 Sol, GPT-5,
and GPT-5-nano each rejected 3; Gemini 3.5 Flash-Lite rejected 2; and Gemini 3.8 Flash,
Gemini 3.1 Pro (preview), and Gemini 4 Neon each rejected 1, against 11 for Haiku and 3
for GPT-5-mini in Table~\ref{tab:judges}. Every screened judge fell short of the rule, so
we cancelled the planned regrade by a strict judge from another provider. In a separate,
descriptive analysis, each of the seven screened judges graded the 547 saved answers of
the Lift run, and we scored Lift with each judge's grades alone
(Table~\ref{tab:mem0judges}). At the evidence tier, eight of the nine judges gave
``system beats flat retrieval'', with differences of $+20.0$ to $+23.3$ points against
BM25 and $+18.3$ to $+21.7$ points against document order; Haiku alone left the difference unresolved, at $+7.5$ points against both. Of the answers that the majority
grades accept, Haiku rejected 35\% of Mem0's (35 of 100), 24\% of BM25's (18 of 74), and
25\% of document order's (19 of 75); every other judge rejected at most 5 answers in each
arm. The seven judges come from two providers other than Anthropic, and GPT-5 and
GPT-5-nano belong to the same family as GPT-5-mini, so the agreeing judges are partly
dependent on one another. Their agreement still limits how much the majority grades
depend on Claude Opus 5.5, because every one of them comes from a provider other than
Anthropic. At the ingest tier, the verdict depended on the judge: GPT-5-nano, Gemini 3.1 Pro, and Gemini 4 Neon gave ``no measurable advantage'', an action verdict, and the other six judges left the difference unresolved, because the upper bound of at least one interval reached the 5-point margin. Under every judge, Mem0 scored below both baselines
at the ingest tier, by 0.8 to 12.5 points.

\begin{table}[t]
\centering
\small
\begin{tabular}{lcccc}
\toprule
 & \multicolumn{2}{c}{Evidence tier: Mem0 minus} & & \\
Judge & BM25 & Doc order & Evidence verdict & Ingest verdict \\
\midrule
Claude Haiku 5.5 & $+7.5$ & $+7.5$ & not resolved & not resolved \\
GPT-5-mini & $+22.5$ & $+20.8$ & beats flat & not resolved \\
GPT-6.2 Sol & $+20.0$ & $+20.8$ & beats flat & not resolved \\
GPT-5 & $+23.3$ & $+21.7$ & beats flat & not resolved \\
GPT-5-nano & $+20.8$ & $+18.3$ & beats flat & no advantage \\
Gemini 3.8 Flash & $+22.5$ & $+21.7$ & beats flat & not resolved \\
Gemini 3.1 Pro (preview) & $+21.7$ & $+21.7$ & beats flat & no advantage \\
Gemini 3.5 Flash-Lite & $+21.7$ & $+19.2$ & beats flat & not resolved \\
Gemini 4 Neon & $+20.8$ & $+20.8$ & beats flat & no advantage \\
\midrule
Majority of three & $+21.7$ & $+20.8$ & beats flat & not resolved \\
\bottomrule
\end{tabular}
\caption{Lift on Mem0 under each judge alone: the evidence-tier differences (points)
between Mem0 and each flat baseline on 120 LoCoMo questions, and the verdicts at the
evidence and ingest tiers. Every judge graded the same 547 saved answers. ``Beats flat''
is ``system beats flat retrieval'', ``no advantage'' is ``no measurable advantage'' (an
action verdict), and ``not resolved'' is ``difference not resolved''.}
\label{tab:mem0judges}
\end{table}

\paragraph{Human review of the regrade on 120 questions.} We drew 15 of Mem0's answers
and 15 baseline answers at random from the 149 answers on which Haiku and GPT-5-mini disagreed, together
with 10 control answers on which both judges agreed (5 graded correct, 5 graded
incorrect). We graded the 40 answers in shuffled order against the reference
answer, with the cited evidence turn in view and without the judges' grades or the arm
that produced each answer. The written instructions interpret the judge prompt: an answer
is correct when it states the information that the reference answer gives, extra detail
is acceptable when it is consistent with the evidence, and a reference answer that looks
wrong is still the standard, with the problem recorded separately. The 40 answers came from 34 questions, because six questions contributed two answers from different arms.

On the 30 disputed answers, we agreed with the Opus grade and with the majority
grade on all 30 (Wilson 95\% CI 89--100\%), with GPT-5-mini on 27, and with Haiku on 3
(10\%, CI 3--26\%). Haiku had rejected all 15 of Mem0's disputed answers, and we
accepted all 15. Of the 15 baseline answers, Haiku had rejected 14; we accepted 12
of these and agreed with Haiku on the other 2, and accepted the one answer that Haiku
accepted and GPT-5-mini rejected. On the 10 controls, we agreed with both judges
on all 10. With one answer per question, we agreed with Opus on all 26 disputed
answers. We also recorded problems with keys. In one control, the reference answer
places an event on the Sunday before a session, while the conversation places it on the
Saturday; the baseline answer gives the Saturday's date, and every judge graded it
incorrect against the key, as did we. Another key has a typographical error that
leaves its grade unchanged.

The review supports the majority grades of the Lift run and the direction of Haiku's
errors on Mem0, within the limits of its design. We conducted the review alone, so it has
one reviewer, who is not independent of the work.
Its rule that extra detail consistent with the evidence is acceptable settles the point on
which Haiku and GPT-5-mini disagreed, so the agreement with the majority partly follows
from the rubric; a reviewer who applied Haiku's standard would side with Haiku more often.
The arm was hidden from us, but Mem0's answers have a recognizable style (they are
long, with a median of 146 characters, and they state absolute dates and specific
details), so the blinding to the arm is incomplete. With 30 disputed answers, the review
bounds the tie-breaking judge's disagreement with our grades at about 11\% (the upper
end of the interval). The error rate of the majority grades on the answers on which the
first two judges agreed remains unmeasured.

\paragraph{Lift on 400 questions.} OpenAI retired GPT-5-mini before the extension, so
the second judge needed a replacement. We chose GPT-6.2 Sol because, on the 547 graded
answers of the first 120 questions, it agreed with the original majority grades more
often than any other judge of Table~\ref{tab:mem0judges}: on 536 answers, against 528 for
GPT-5-mini itself and 512 to 530 for the other six screened judges. Haiku, Sol, and Opus
regraded all 1,850 graded answers of the 400 questions, the first 120 included. On the
first 120 questions, the new majority grades agreed with the original on 534 of 547
answers. That agreement follows from the way we chose Sol, so it is weak evidence about the new
panel; Haiku's grades, which we excluded from the choice, are the check on it (below).
On the first 120 questions, the new majority grades gave accuracies of 82.5\% for Mem0,
61.7\% for BM25, and 60.8\% for document order, and so evidence-tier differences of
$+20.8$ points against BM25 and $+21.7$ against document order; the original majority grades gave 83.3\%, 61.7\%, and 62.5\%, and so $+21.7$ and $+20.8$. On all 400 questions,
under the majority grades, the difference between Mem0 and the BM25 baseline at the
evidence tier was $+14.2$ points (95\% CI $+9.0$ to $+19.6$), and against document order
$+16.2$ points ($+11.0$ to $+21.5$), with Holm-adjusted $p < 0.001$ for both, and the verdict was ``system beats flat retrieval''. The 280 added questions gave a smaller lead
than the first 120 ($+11.4$ points against BM25 and $+13.9$ against document order), so
the first sample overstated the size of Mem0's advantage. At the ingest tier, the difference was $-7.2$ points against BM25 (95\% CI $-11.8$ to $-2.8$; Holm-adjusted
$p = 0.004$) and $-6.0$ points against document order ($-10.6$ to $-1.5$; $p = 0.013$),
and the verdict was ``flat retrieval beats the system'', an action verdict. Sol's grades alone gave the same verdicts at both tiers ($+14.5$ and $+16.0$ points at the evidence
tier, $-7.2$ and $-6.2$ at the ingest tier). On the 97 temporal questions, the accuracy was 75\% with Mem0's memories (Wilson 95\% CI 66--83\%) and 63\% with the BM25 baseline
(53--72\%); this comparison is also descriptive.

Under Haiku alone, the evidence-tier difference was $+6.0$ points against BM25 (95\% CI
$+0.5$ to $+11.5$; Holm-adjusted $p = 0.042$) and $+8.2$ points against document order
($+2.5$ to $+14.0$; $p = 0.020$), so Haiku also gave ``system beats flat retrieval'' on 400 questions; at the ingest tier it gave ``flat retrieval beats the system'' ($-9.8$ and
$-7.8$ points). Haiku's grades alone therefore reproduced both verdicts of the new majority
independently of the choice of Sol. Its evidence-tier verdict is also the one that the
defective keys can change: when every answer to the 25 questions with defective keys is
graded in the baselines' favor, Haiku's result becomes ``difference not resolved''
(Answer keys on 400 questions, below). Haiku still rejected Mem0's answers more often than the baselines': at the
evidence tier, Haiku rejected 91 of Mem0's answers that Sol accepted, against 58 for BM25
and 60 for document order. Haiku's grades cut Mem0's evidence-tier lead from 14.2 to 6.0
points against BM25 and from 16.2 to 8.2 against document order, about half, and with 400
questions the smaller lead was still resolved. The choice of panel thus changed the size
of the evidence-tier lead, from $+6.0$ under the strictest judge to $+14.2$ under the
majority, and left its direction unchanged.

\paragraph{Shared conversations.} The 400 questions come from 10 conversations (25 to 55
questions each), and the questions about one conversation share one memory, so their
outcomes can be correlated. We repeated the majority-grade comparison with each
conversation left out in turn. Against BM25, the evidence-tier difference ranged from
$+13.0$ to $+16.0$ points and the ingest-tier difference from $-9.1$ to $-5.6$ points, so
both results kept their direction whichever conversation was left out. A bootstrap that resampled whole conversations (4,000 resamples) gave 95\% intervals of $+8.8$ to $+20.1$ points at
the evidence tier and $-13.1$ to $-1.1$ points at the ingest tier against BM25, and
$+10.0$ to $+22.8$ and $-10.5$ to $-1.6$ points against document order. Both tiers kept their direction under this analysis. The conversations differed widely: against BM25, the evidence-tier difference in a single conversation ranged from $-4.0$ to $+26.3$ points and
the ingest-tier difference from $-28.0$ to $+10.5$ points. With ten conversations, these
intervals describe this set of histories, and other histories can give other results.

\paragraph{Answer keys on 400 questions.} The auditor flagged 46 of the 400 LoCoMo keys:
12 of the first 120 and 34 of the 280 added keys (9 \textsc{wrong}, 10
\textsc{ambiguous}, and 27 \textsc{unsupported} in all). The auditor saw only the question,
the key, and the turn that LoCoMo cites as evidence. We reviewed each key against the whole
conversation, because Mem0 ingested the whole conversation and the judges grade every
answer against the key. The review mixed the 46 flagged keys with 46 keys that the auditor
labeled \textsc{ok}, and we judged them without seeing the auditor's labels. We confirmed
18 of the 46 flags as defects and found 1 defect among the 46 \textsc{ok} keys. On 18 of
the 27 \textsc{unsupported} flags, the conversation supports the key, which an auditor that
sees only the cited turn cannot check.

An independent audit of LoCoMo \citep{locomo-audit} lists 30 of our 400 keys as errors that
change a score. Our review had confirmed 15 of them and judged 8 sound, and our auditor had
labeled the other 7 \textsc{ok}, so our review had not examined them. That audit also lists
4 of our defects as correct keys, and 11 of the keys that our auditor flagged and we judged
sound as keys whose only error is the cited turn, which agrees with our account of the
\textsc{unsupported} flags. We reviewed the 15 keys that it lists and we had either judged
sound or not examined, mixed with 15 keys that both reviews had passed, without
seeing which items were disputed. We judged 2 of the 8 keys defective that we had
previously judged sound and 4 of the 7 keys that we had not examined, and we judged all 15
controls sound.

After this second review, we count 25 of the 400 keys as defective (6.2\%, 95\% CI
4.3--9.1\%), close to the 6.4\% that the independent audit reports for LoCoMo as a whole.
The count is a lower bound: most of the 354 keys that our auditor labeled \textsc{ok} were
checked only by the independent audit, and all 15 controls of the second review were
sound.
The auditor flagged 19 of them, so 19 of its 46 flags were defects (41\%, 95\% CI
28--56\%), and the other 6 were keys that it labeled \textsc{ok}, 2 of them among the 46
sampled controls (4.3\%, 95\% CI 1.2--14.5\%). As on BioASQ (Section~\ref{sec:ev}), where
half of the flags were false, the flags required a review before any key could be
corrected, and the auditor also missed defects. Of the 25 defective keys, 12 answer for the
wrong speaker: the question names one speaker, and the key gives the other speaker's
answer. Nine give a wrong date or describe an event from another date, two give one part of
a two-part answer, one answers a different question about the same event, and one names a
city that the conversation never states. On the 110 keys that both reviews covered, our
final verdicts and the independent audit agreed on 97 (Cohen's $\kappa = 0.69$). An LLM
performed most of that audit, so the agreement compares two reviews that both relied on an
LLM.

We left the keys unchanged in every run and measured the effect of the defective keys
without new judge calls. We removed the 25 questions and recomputed
Lift's decision on the other 375. Under the majority grades, the difference between Mem0
and the BM25 baseline was $+15.5$ points at the evidence tier (95\% CI $+10.0$ to $+21.0$)
and $-6.1$ points at the ingest tier ($-10.8$ to $-1.5$; Holm-adjusted $p = 0.026$), and
both verdicts were the same as on 400 questions. Both verdicts were also the same under
Haiku's grades alone and under Sol's grades alone, and every result on the first 120
questions was the same without its 8 defective keys. We also bounded the effect: we set
the grades of the 101 judged answers to these questions against each verdict, first in
Mem0's favor and then in the baselines' favor, kept the 24 declines incorrect under the
abstention rule, and recomputed Lift's decision. Under the majority grades, the
evidence-tier verdict on 400 questions held in both directions, and the ingest-tier
verdict, ``flat retrieval beats the system'', became ``difference not resolved'' when the
grades favored Mem0. On the first 120 questions (8 defective keys, 32 judged answers), the
evidence-tier verdict held, and the ingest-tier result, ``difference not resolved'',
became ``no measurable advantage'' when the grades favored the baselines. Under each judge
alone, the same two ingest-tier results changed, and Haiku's evidence-tier verdict on 400
questions also became ``difference not resolved'' when the grades favored the baselines.
The bound assumes that every judge call on a defective key went against the verdict, so it
gives the largest possible effect of the defective keys; the result on the 375 questions
gives the verdicts without them. Finally, we also removed the 9 keys that the independent
audit lists and our review judged sound, 34 questions in all, and recomputed Lift's
decision on the other 366. Under the majority grades, the evidence-tier difference against
BM25 was $+16.1$ points (95\% CI $+10.6$ to $+21.7$), and the verdict was unchanged. The
ingest-tier difference was $-5.2$ points (95\% CI $-9.9$ to $-0.6$; Holm-adjusted
$p = 0.074$). The interval excludes zero, but the Holm-adjusted McNemar test alone decides
the direction (Section~\ref{sec:method}), so the verdict became ``no measurable
advantage''. Under Haiku's
grades alone and under Sol's grades alone, both verdicts were unchanged (ingest tier,
Holm-adjusted $p = 0.009$ and $0.049$). The ingest-tier verdict on 400 questions therefore
depends on which keys count as defective, while its direction is the same on every set.

\paragraph{Findings.} At equal evidence tokens, Mem0's ten memories gave the reader more correct answers than flat retrieval over the raw conversation, by 14 to 16 points on 400 questions. Once the baselines also received the tokens that Mem0 spent to build its memory, flat retrieval gave more correct answers than Mem0, by 6 to 7 points. The evidence-tier
verdict held on every set of questions with defective keys removed. The ingest-tier verdict
held on the 375 questions whose keys our review found sound; when we also removed the keys
that only an independent audit lists as wrong, flat retrieval still led by 5.2 points, and the
lead fell short of significance after the Holm adjustment under the majority grades. The ingest budget
depends on how many questions each memory serves, so this second result applies at the
rate of reuse in LoCoMo, about 200 questions per conversation; a deployment that answers more questions per conversation gives
the baselines a smaller ingest budget. The case also shows that sharing a judge across
arms does not prevent the judge's errors from changing a verdict. Haiku rejected correct answers
that were more specific than the key, Mem0's evidence led the reader to give more specific
answers, and Haiku's grades therefore lowered Mem0's accuracy more than the baselines'. On
the first 120 questions, this effect changed the evidence-tier verdict from ``system beats
flat retrieval'' to ``difference not resolved''. On 400 questions, it cut Mem0's lead by
about half, and the verdict held. A strict judge therefore changes a verdict most
readily on a small sample, where the reduced lead falls inside a wide interval. The Grader
Audit caught the disagreement in the first run. The majority grades depend on Claude Opus
5.5, which decided every disagreement, although the seven judges from other providers
reached the same evidence-tier verdict on the first 120 questions without Opus. The judge error
rates of Section~\ref{sec:ev} belong to a different panel, whose majority included Gemini
3.8 Flash in place of Opus, and checking Opus against labels that Opus drafted would be
circular, so the human review above compared the regrade with a person.

\section{Discussion}
\label{sec:discussion}

\paragraph{The reliability of an evaluation can be measured.} An audit is itself a
measurement procedure, and its error rates can be measured on cases whose answers are
known. Simulated clients fix the correct verdict, mixed
clients fix the size of a difference, and planted key errors fix which keys are defective.
These measurements also changed the diagnostics. The first equivalence rule compared the
client only with the baseline that scored highest in the sample, and it returned false
findings of equivalence in 2.5\% of the relevant replicates, against 0.5\% for the rule we
adopted (Section~\ref{sec:selection}). The BM25-as-client run on PMC with Sonnet, in which the arms
differed on 2 of 120 questions, shows why we replaced the percentile bootstrap with a score interval
(Section~\ref{sec:method}). Each defect produces a plausible verdict on a single run, so
only cases with known answers reveal it. We regard this as the paper's main methodological
point: a team can test its evaluation procedure, with controlled experiments, before it
relies on it.

\paragraph{A shared judge can still bias a comparison.} Using the same judge in every
arm is the usual safeguard for a fair comparison, and it suffices only when the judge
treats the answers of every arm alike. In the Mem0 audit, only the evidence differed
between arms. Mem0's memories state absolute dates and specific details, which the
reader's answers repeat. Haiku rejected correct answers that were more specific than the
key, and on the first 120 questions it rejected 35\% of the Mem0 answers that the majority accepted, against 24\%
and 25\% of the baselines' answers. The same interaction can arise wherever the compared
systems change the style of the answers, for example through longer retrieved passages, a
different reader, or a fine-tuned model that answers more tersely. Known judge biases,
such as the preference for longer answers \citep{llm-judge}, are usually discussed as
distortions of absolute scores; when they interact with a property that differs between
arms, they bias the comparison. Comparing the judges' disagreement across arms, as in our regrade, shows whether a bias
falls on one arm more than the others.

\paragraph{Which system is better depends on which resources count.} At equal evidence tokens, Mem0 was 14 to 16 points more accurate than flat retrieval; once the tokens of memory construction joined the baselines' budget, flat retrieval was 6 to 7 points more accurate. Both results kept their direction under
every analysis, although the ingest-tier difference fell short of significance when we
removed every question whose key either audit found defective. The two results measure
different things. The evidence tier measures whether Mem0 selects better
context for the reader. The ingest tier measures whether the whole pipeline, memory
construction included, spends its tokens better than flat retrieval over the raw history
would. The ingest budget depends on how many questions each memory serves, which depends
on the deployment as much as on the system: in LoCoMo, a memory serves about 200
questions, and memories that serve more give the baselines a smaller ingest budget. The expected reuse of a memory is therefore a design
parameter of a memory architecture, alongside the quality of its retrieval, and a claim
that one architecture outperforms another should state which tiers it covers. The rate of reuse at
which the ingest-tier verdict reverses is a question for future work
(Section~\ref{sec:conclusion}).

\paragraph{More questions reduce uncertainty and leave systematic error in place.} In
the calibration grid, where every arm answered in the same style, Haiku made more
questions discordant, which lowered the power of Lift, and more questions offset the loss: a 10-point
gain required 200 to 400 questions with Sonnet under Haiku's grades, against 100 to 200
under the majority. On Mem0, Haiku also lowered
the accuracy of one arm more than the others, and 400 questions left that bias intact. At
400 questions, Haiku's 95\% interval for the evidence-tier difference against BM25 ran from $+0.5$ to $+11.5$ points and excluded the majority's estimate of $+14.2$; against document order, its interval of $+2.5$ to $+14.0$ excluded $+16.2$. The larger sample
narrowed the interval around a biased estimate. The human review, which sided with the
majority on all 30 disputed answers, supports the majority's estimate as the closer one
(Section~\ref{sec:mem0}). A precise result can therefore be
wrong in size while its confidence interval does not reflect the error; disagreement
between judges reveals it. An audit should check its grader before it adds
questions, because a larger sample reduces random error and the Grader Audit detects
systematic error.

\section{Limitations}
\label{sec:limits}

\paragraph{Reference labels.} Claude Opus 5.5 produced the labels that we used to estimate
judge error: drafts that we reviewed and accepted (22 rows) and a spot check
without human review (78 rows). A judge that grades the way Claude Opus 5.5 grades
therefore receives a low error rate, and the ranking of the judges in
Table~\ref{tab:judges} can change under labels from another source. If an independent
expert review disagreed on more than a few rows, the estimates would change.

\paragraph{One strict judge.} Only Claude Haiku 5.5 provides evidence that a strict
judge penalizes specific answers. The seven
judges from OpenAI and Google that we screened all fell short of our rule for strictness,
so whether a strict judge from another provider reproduces the effect remains untested
(Section~\ref{sec:mem0}). On the first 120 Mem0 questions, each of those judges alone gave the majority's evidence-tier verdict, so the size of the change on Mem0 reflects
Haiku's grading; the sweep covered only those 120 questions. Every judge in the sweep
used the same grading prompt, so the sweep measures the effect of the judge model under one
prompt; \citet{who-judges} finds the prompt to be the larger effect on LoCoMo.

\paragraph{Answer-key review.} We reviewed the answer keys alone, so agreement between
human reviewers remains unmeasured. The comparison with an
independent audit of LoCoMo ($\kappa = 0.69$) partly substitutes for one, but an LLM
performed most of that audit. In the second review, we judged 2 of 8 keys defective that we
had judged sound in the first, so a reviewer's verdicts on such keys can change between
readings. On LoCoMo, the rate at which the auditor missed defects rests on 2 defects among
46 sampled \textsc{ok} keys, and its interval is wide (1.2 to 14.5\%). The analyses
without the defective questions depend on which keys count as defective, and the
ingest-tier verdict changed with that choice.

\paragraph{Planted effects.} Mixed clients produce small effects by combining large ones.
A real system can differ from flat retrieval in ways that mixing does not reproduce, for
example by retrieving the answer passage together with distractors. Our detection rates
apply to effects constructed in this way.

\paragraph{Coverage.} We calibrated the diagnostics on simulated clients and applied them
to one real system, Mem0 in its open-source release with default models, on one corpus;
a production deployment remains unaudited. The grid covers two corpora and two readers.
Haiku graded the grid, and a majority of three judges, in which Claude Opus 5.5 decided every disagreement, regraded it. We checked the tie-breaking judge on 30 disputed
answers from the Mem0 audit and agreed on all 30; the grid's regrade has yet to be
checked by a person. Our BM25 implementation omits stemming and stop words, and the
baselines include only sparse and order-based retrieval, without a dense retriever. A stronger baseline can only reduce the
client's measured lead, so the measured advantage is an upper bound. The simulated
clients and Mem0's search both run without extra model calls, so the query tier remains
untested; the Mem0 audit exercised the ingest tier, whose budget depends on how many
questions share one memory. The Mem0 audit used 400 questions from 10 conversations of
one corpus. Its evidence-tier lead over BM25 was $+21.7$ points on the first 120 questions
under the original majority grades and $+14.2$ points on all 400, so the direction of the result is better supported than its
size, and ten conversations limit how far the result extends to other histories. We measured accuracy only and left latency and dollar cost aside.

\paragraph{Design parameters.} The regime thresholds (15\% and 50\%) and the 5-point
equivalence margin are design choices, and the error rates that we report apply at these
settings.

\paragraph{Hosted models.} Providers update hosted models over time. Each report records
the model identifiers that the provider returned, and later runs can give different
results. Providers also retire models: in December 2026, OpenAI retired GPT-5-mini, the
second judge of the grid's majority grades and of the first Mem0 regrade, and the 400-question
regrade used GPT-6.2 Sol in its place. The saved grades reproduce our analyses without
model calls.

\section{Conclusion}
\label{sec:conclusion}

An evaluation of a RAG or memory system can mislead when its questions are answerable
without retrieval, when its judge or answer key grades incorrectly, or when a simpler
system is as accurate at the same budget. \pg{} tests for each of these on a team's own
data, and our experiments measured how often each of its findings was wrong. On Mem0, the
token accounting decided which system won, and a strict judge shared by every arm cut
Mem0's lead by about half, an error that persisted at 400 questions while the interval
narrowed. A Lift run should therefore use a judge that the Grader Audit has checked and
state which tiers its comparison covers. Future work includes audits of other memory systems and corpora, a
regrade of the Mem0 answers by a strict judge from another provider, if one exists, a review by independent
graders, a calibration grid with more readers to separate the effects of answer style,
token estimation, and reader accuracy on the number of questions Lift needs, dense
baselines, tests of the query tier on systems that make extra model
calls at query time, and reference labels adjudicated by experts. A sweep of baseline
budgets could also find the number of questions per memory at which the difference
between the system and flat retrieval at the ingest tier reaches zero.

\section*{Use of AI assistance}

Large language models are part of the method of this paper: they answered the questions,
graded the answers, wrote the PMC questions, audited the answer keys, and drafted the
reference labels. Sections~\ref{sec:bm}--\ref{sec:mem0} and Appendix~\ref{app:models}
identify each model and its role. In preparing the manuscript, we used Claude
(Anthropic) to review drafts for consistency between the text and the tables, to check
references against their sources, and to revise wording, and used Claude Code (Anthropic)
to help write and test the code of \pg{}. We take full responsibility for the
content.

\section*{Reproducibility}

\begin{sloppypar}
\pg{} is available under Apache-2.0 at \url{https://github.com/ProvSight/ProvGauge},
together with the experiment scripts and the exact commands for every run in this paper
(\texttt{experiments/README.md}). The repository leaves out the datasets. To obtain BioASQ,
a user must register with the BioASQ challenge; LoCoMo is available from its authors'
repository; and the PMC case reports come from the PubMed Central open-access subset
through NCBI E-utilities. The scripts rebuild every input from the user's own copy. The
spending on priced models for the calibration experiments was \$8.89; the OpenAI and
Gemini judge calls in the Regime and Grader Audit runs are unpriced. The Mem0 audit cost \$32.68
(memory construction \$21.15, Lift \$10.37, Regime \$0.15, Grader Audit \$0.49 without
GPT-5-mini, regrade \$0.52), the regrade of the calibration grid cost \$1.22, and the
screen for a strict judge from another provider cost \$1.86. The regrade of the Mem0
answers by the seven screened judges cost \$10.37 (\$10.367, against \$10.371 for the
Mem0 Lift run; we priced the Gemini calls at upper-bound estimates). Extending the Mem0 audit to 400 questions cost \$25.34 (Lift
\$23.64 for the 280 added questions and the regrade of all 400 questions \$1.70), and the
audit of the 280 added keys cost \$1.18.
\end{sloppypar}

\bibliographystyle{plainnat}
\bibliography{references}

\clearpage
\appendix
\section{Model identifiers and run dates}
\label{app:models}

Table~\ref{tab:models} lists the model identifiers that \pg{} sent to each provider and
the dates of the runs (UTC), as the run reports record them. \pg{} sent each model only
its prompt, without sampling parameters, so every model ran at its provider's default
settings.

\begin{table}[h!]
\centering
\footnotesize
\begin{tabular}{lll}
\toprule
Role & Model identifier (provider) & Run dates \\
\midrule
PMC question generation & \texttt{claude-opus-4-7} (Anthropic) & 2026-06-10 \\
Regime: answers & \texttt{claude-sonnet-5-5} (Anthropic) & 2026-11-20 to 2026-11-21 \\
Regime and Grader Audit: judges & \texttt{claude-haiku-5-5} (Anthropic) & 2026-11-20 to 2026-11-21 \\
 & \texttt{gpt-5-mini} (OpenAI) & 2026-11-21 \\
 & \texttt{google/gemini-3.8-flash} (Vertex AI) & 2026-11-21 \\
Answer-key auditor & \texttt{claude-opus-5-5} (Anthropic) & 2026-11-21; 2026-12-01 \\
Label drafts and spot check & \texttt{claude-opus-5-5} (Anthropic) & 2026-11-26 \\
Lift: readers & \texttt{claude-sonnet-5-5} (Anthropic) & 2026-11-29 to 2026-12-01 \\
 & \texttt{gpt-6.2-sol} (OpenAI) & 2026-12-01 \\
Lift: judge & \texttt{claude-haiku-5-5} (Anthropic) & 2026-11-29 to 2026-12-01 \\
Lift regrade: judges & \texttt{gpt-5-mini} (OpenAI) & 2026-12-07 to 2026-12-08 \\
 & \texttt{claude-opus-5-5} (Anthropic) & 2026-12-07 to 2026-12-08 \\
Mem0: fact extraction & \texttt{gpt-5-mini} (OpenAI) & 2026-12-06 to 2026-12-07 \\
Mem0: embeddings & \texttt{text-embedding-3-small} (OpenAI) & 2026-12-06 to 2026-12-07 \\
Mem0 audit: reader & \texttt{claude-sonnet-5-5} (Anthropic) & 2026-12-07 \\
Mem0 audit: judges & \texttt{claude-haiku-5-5} (Anthropic) & 2026-12-07 \\
 & \texttt{gpt-5-mini} (OpenAI) & 2026-12-07 \\
Mem0 audit: key auditor & \texttt{claude-opus-5-5} (Anthropic) & 2026-12-07; 2026-12-19 \\
Strict-judge screen & \texttt{gpt-6.2-sol} (OpenAI) & 2026-12-08 \\
 & \texttt{gpt-5-2025-08-07} (OpenAI) & 2026-12-08 \\
 & \texttt{gpt-5-nano-2025-08-07} (OpenAI) & 2026-12-08 \\
 & \texttt{google/gemini-3.8-flash} (Vertex AI) & 2026-12-08 \\
 & \texttt{google/gemini-4-neon} (Vertex AI) & 2026-12-08 \\
 & \texttt{google/gemini-3.1-pro-preview} (Vertex AI) & 2026-12-08 \\
 & \texttt{google/gemini-3.5-flash-lite} (Vertex AI) & 2026-12-08 \\
Mem0 judge sweep & the seven models of the strict-judge screen & 2026-12-09 to 2026-12-10 \\
Gate regrade: judges & \texttt{claude-haiku-5-5} (Anthropic) & 2026-12-17 \\
 & \texttt{google/gemini-3.8-flash} (Vertex AI) & 2026-12-17 \\
Mem0, 400 questions: search & \texttt{text-embedding-3-small} (OpenAI) & 2026-12-17 to 2026-12-18 \\
Mem0, 400 questions: reader & \texttt{claude-sonnet-5-5} (Anthropic) & 2026-12-17 to 2026-12-18 \\
Mem0, 400 questions: judges & \texttt{claude-haiku-5-5} (Anthropic) & 2026-12-17 to 2026-12-18 \\
 & \texttt{gpt-6.2-sol} (OpenAI) & 2026-12-18 \\
 & \texttt{claude-opus-5-5} (Anthropic) & 2026-12-18 \\
\bottomrule
\end{tabular}
\caption{Model identifiers and run dates.}
\label{tab:models}
\end{table}

\end{document}